\documentclass[final,5p,10pt,lefttitle,nopreprintline]{elsarticle}
\usepackage[T1]{fontenc}
\usepackage{lmodern,amsmath,amssymb,bm,booktabs,tabularx}
\usepackage{algorithm,algpseudocode}
\usepackage{xcolor}
\usepackage{xurl}
\usepackage[colorlinks=true,linkcolor=blue!45!black,citecolor=blue!45!black,urlcolor=blue!45!black]{hyperref}
\usepackage{microtype}
\usepackage{placeins,stfloats,flushend}
\usepackage{caption}
\newcommand{\tablestyle}{\centering\footnotesize
  \setlength{\tabcolsep}{6pt}\renewcommand{\arraystretch}{1.15}}
\newcommand{\tablenotes}[1]{\par\smallskip
  \begin{minipage}{\linewidth}\footnotesize\raggedright #1\end{minipage}\par}
\patchcmd{\MaketitleBox}{\elsaddress\par\vskip36pt}{\elsaddress\par\vskip16pt}{}{}

\AtBeginEnvironment{thebibliography}{\raggedright\interlinepenalty=10000}
\newcommand{\vect}[1]{\bm{#1}}
\newcommand{\widegraphic}[1]{\includegraphics[width=\linewidth]{#1}}
\journal{Nuclear Instruments and Methods in Physics Research A}
\begin{document}
\begin{frontmatter}
  \title{Dynamic-aperture optimization of a steady-state microbunching ring model using neural priors and local Gaussian processes}
  \author[dept]{Lei Hu\corref{cor1}}
  \ead{hul22@mails.tsinghua.edu.cn}
  \cortext[cor1]{Corresponding author}
  \author[dept,center]{Zhilong Pan}
  \author[dept,lab]{Jingyuan Zhao}
  \author[dept]{Chuanxiang Tang}
  \author[institute]{Xiujie Deng}
  \affiliation[dept]{organization={Department of Engineering Physics, Tsinghua University},
    city={Beijing},citysep={ },postcode={100084},country={China}}
  \affiliation[institute]{organization={Institute of Advanced Study, Tsinghua University},
    city={Beijing},citysep={ },postcode={100084},country={China}}
  \affiliation[center]{organization={National Engineering Research Center of Dangerous Articles and Explosives Detection Technologies},
    city={Beijing},citysep={ },postcode={100084},country={China}}
  \affiliation[lab]{organization={Key Laboratory of Particle and Radiation Imaging, Tsinghua University},
    city={Beijing},country={China}}
  \begin{abstract}
    Expensive multiobjective optimization aims to obtain a high-quality, well-distributed Pareto front under a limited budget of function evaluations (FE). In accelerator design, optimizing dynamic aperture (DA) and momentum acceptance (MA) typically requires multi-turn tracking of numerous particles through the accelerator lattice, making function evaluations computationally expensive. Achieving this goal is challenging because costly evaluations must be allocated effectively among competing objectives while balancing convergence, exploration, and Pareto-front coverage. Surrogate-assisted methods can improve evaluation efficiency, but capturing both global objective trends and local response variations while maintaining search diversity remains difficult. To address these challenges, we propose the Shared Neural Prior Gaussian Process-assisted Evolutionary Algorithm (SNP-GPEA). A shared neural-network prior captures global objective trends, while local Gaussian-process residual models refine regional predictions and quantify uncertainty. Directional local search and genetic variation generate complementary candidates, and lower-confidence-bound screening selects promising evaluations by balancing predicted improvement, uncertainty, and front coverage. Evaluation feedback further adapts the models and search strategy. The algorithm is applied to the joint optimization of on-momentum and off-momentum dynamic apertures in a 600~MeV steady-state microbunching (SSMB) storage-ring model as an example. At 19,328 submitted FE, SNP-GPEA achieves a mean archive hypervolume (HV) of $80.72$, a 32.5\% improvement over the neural network-based multiobjective genetic algorithm (NBMOGA), with higher HV in all six matched-seed runs. These results demonstrate that SNP-GPEA improves Pareto-front quality and coverage within a fixed evaluation budget, providing an effective approach for storage ring DA and MA optimization.
  \end{abstract}

\end{frontmatter}

\section{Introduction}
\label{sec:introduction}

Steady-state microbunching (SSMB) storage rings combine stored-beam operation with the longitudinal transport needed for sustained microbunching~\cite{Ratner2010,Deng2026,Deng2021}. Unlike conventional storage-ring light sources, which generally produce largely incoherent synchrotron radiation, SSMB aims to generate high-repetition-rate coherent radiation by maintaining microbunching in a stored electron beam on a turn-by-turn basis~\cite{Deng2021}. In SSMB schemes employing transverse--longitudinal coupling, the longitudinal phase-space evolution is linked to transverse single-particle dynamics, making nonlinear transverse motion relevant to lattice design~\cite{Deng2020}. Their usable transverse acceptance is characterized here by the finite-turn dynamic aperture (DA). The sextupole-family strengths reshape the nonlinear motion and affect on-momentum and off-momentum particles differently, so improving one DA can conflict with improving the other~\cite{Ehrlichman2016}. SSMB DA optimization therefore has two central difficulties. First, one complete evaluation scans many initial particle coordinates at three momentum offsets and tracks each surviving trajectory for as many as 4000 turns, making the evaluation time-consuming. Second, the two DA objectives form a multiobjective trade-off rather than a single best setting. The problem is consequently not only an expensive optimization problem (EOP)~\cite{Li2022,Roussel2024} but also a complex multiobjective optimization problem (MOP)~\cite{Yang2011}. The computational objective is not to make an individual tracking call cheaper. It is to obtain a converged and well-covered Pareto front within the same limited budget of submitted function evaluations (FE).

Multiobjective evolutionary algorithms provide useful but incomplete building blocks for this task. The nondominated sorting genetic algorithm II (NSGA-II) preserves population diversity through nondominated ranking and crowding distance~\cite{Deb2002}. However, it evaluates every generated offspring using the true objective functions, so expensive tracking directly limits how many generations can be explored. Consequently, surrogate-assisted evolutionary algorithms (SAEAs) have been employed to tackle EOPs~\cite{Jin2011,Li2022}. SAEAs address this bottleneck by comparing many inexpensive predictions before selecting a small evaluation batch. They can therefore make better use of existing evaluations than direct evolutionary search, and neural surrogates have improved evaluation allocation in accelerator design~\cite{Edelen2020,Lu2023}. The neural network-based multiobjective genetic algorithm (NBMOGA), for example, screens a larger genetic pool using learned objective values~\cite{Wan2020}. Although this improves the use of evaluated data, its global neural network (NN) cannot provide the predictive uncertainty used in Gaussian-process (GP) acquisition and may fail to resolve response changes in sparsely sampled local regions. The multiobjective multi-generation Gaussian process optimizer (MG-GPO) adds GP prediction and uncertainty to evolutionary screening~\cite{Huang2019,Song2020}. However, dense GP fitting becomes increasingly costly as the training set grows, which limits the amount of history that can be modeled directly~\cite{RasmussenWilliams2006}. Moreover, relying solely on evolutionary candidate pools can make it difficult to achieve both effective local convergence and broad population coverage. These strengths and limitations motivate a combined method that shares global information, corrects it locally with uncertainty, and improves convergence without sacrificing population diversity or Pareto-front coverage.

To address these challenges, we propose a Shared Neural Prior Gaussian Process-assisted Evolutionary Algorithm (SNP-GPEA). A shared NN, trained on accumulated true evaluations, supplies a common prior mean to every regional GP and thereby transfers information among search regions. Each local GP fits the residual response and provides the uncertainty needed for exploration. Augmented scalarization and reference directions organize local searches toward different on-momentum/off-momentum trade-offs~\cite{Knowles2006,Chugh2018}. These directional proposals are combined with candidates generated by cross-region crossover and multiscale mutation, balancing local refinement and global exploration in the twelve-dimensional sextupole space. Lower-confidence-bound (LCB) screening selects the tracking batch by considering predicted objective quality, uncertainty, objective extremes, and sparsely represented directions. The newly evaluated DA values then update the shared prior, regional residual models, local search widths, and direction allocation. These modules form a unified evaluation loop that integrates global and local surrogate modeling, candidate generation, and adaptive FE allocation.

The methodological contributions are threefold. First, a shared NN prior and regional GPs with capped training-set sizes form a two-scale surrogate model. The NN transfers information across search regions, while the GPs provide local corrections and predictive uncertainty without requiring a single GP to fit the entire evaluation history. Second, directional local optimization and genetic variation create complementary candidate sources that compete in one LCB screening step. This coupling targets several trade-off directions while preserving population diversity and coverage. Third, evaluation feedback is categorized into four outcomes: realized scalar improvement, prediction error, numerical failure, and directional stagnation. These outcomes guide model updates, adjustments to regional search widths, and the reassignment of local search tasks. Standard benchmarks and ablation experiments assess this combined architecture, after which the SSMB study tests its practical use under identical initial decisions and FE budgets. Section~\ref{sec:physics} defines the ring problem, Section~\ref{sec:method} presents SNP-GPEA, and Section~\ref{sec:protocol} describes the comparison protocol and reports the benchmark, ablation and SSMB results. Section~\ref{sec:conclusions} summarizes the conclusions and future directions.
\section{SSMB dynamic-aperture optimization problem}
\label{sec:physics}

\subsection{Sextupole-strength decision variables}

The application is a 600~MeV steady-state microbunching (SSMB) storage-ring model developed by the Tsinghua University SSMB group. The evaluator performs multi-turn tracking of transverse and longitudinal particle motion. The optimization varies twelve sextupole families distributed around the ring. All other lattice parameters remain fixed throughout the optimization.

The decision vector is
\begin{equation}
      \vect{u}=(K_{2,1},\ldots,K_{2,12})^{\mathsf T}\in\mathbb{R}^{12},
      \label{eq:decision-vector}
\end{equation}
where the sextupole names are marked as S1--S4, S1O--S4O, and S1R--S4R. In the evaluator, $K_2=(B\rho)^{-1}\partial^2 B_y/\partial x^2$ denotes the normalized sextupole strength, where $B\rho$ is the magnetic rigidity and $B_y$ is the vertical magnetic field~\cite{Wiedemann2015}. Each independent sextupole-strength component lies in $[-1500,1500]$~m$^{-3}$. The sextupoles have length $L=0.1$~m. Each inverse-polarity partner is assigned the negative of its independent component.

\subsection{Particle launch, aperture scan, and objectives}

Particle motion is represented by
$\vect{\xi}=(x,\allowbreak p_x,y,\allowbreak p_y,z,\allowbreak\delta)$, where $x$ and $y$ are the transverse positions, $p_x$ and $p_y$ are the corresponding normalized canonical momenta, $z$ is the longitudinal coordinate, and
\begin{equation}
      \delta=\frac{P-P_0}{P_0}
      \label{eq:momentum-offset}
\end{equation}
is the relative momentum deviation for particle momentum $P$ and reference momentum $P_0$. Along transverse scan angle $\theta_j$, measured from the positive horizontal axis in the initial $x$--$y$ plane, a particle is launched at
\begin{equation}
      \vect{\xi}_0(r,\theta_j,\delta_0)
      =(r\cos\theta_j,0,r\sin\theta_j,0,0,\delta_0),
      \label{eq:particle-launch}
\end{equation}
with initial momentum deviation $\delta_0\in\{0,\allowbreak+0.005,\allowbreak-0.005\}$. The value $\delta_0=0$ is used for the on-momentum dynamic aperture (DA), and $\delta_0=\pm0.005$ for the two off-momentum scans. These labels describe the launch condition. Longitudinal kicks and damping can change $\delta$ during tracking.

The evaluator scans the upper half-plane along eleven uniformly spaced angles $\theta_j\in[0,\pi]$, where $\theta_j$ denotes the transverse scan angle. Along each direction, the initial radial offset $r$ is scanned up to $r_{\max}=0.7$ mm, with particle tracking performed for up to 4000 turns to determine the dynamic-aperture boundary.

The radial DA for initial momentum deviation $\delta_0$ is
\begin{equation}
      D(\delta_0;\vect{u})
      =\min_{j}
      r_j(\delta_0;\vect{u})
      \sqrt{\frac{\cos^2\theta_j}{\sigma_x^2}
            +\frac{\sin^2\theta_j}{\sigma_y^2}}.
      \label{eq:da}
\end{equation}
Here, $r_j(\delta_0;\vect{u})$ is the radial boundary returned
by the finite-turn aperture scan along $\theta_j$. Taking the minimum over $j$ gives the smallest normalized radial acceptance among the sampled directions. At the tracking entrance, the Twiss parameters are $\beta_x=2.1004$~m, $\beta_y=4.2297$~m, and $\alpha_x=\alpha_y=0$. The fixed scaling emittances $\varepsilon_x=\varepsilon_y=10^{-9}$~m give the entrance beam sizes
$\sigma_x=\sqrt{\beta_x\varepsilon_x}=45.83~\mu$m and
$\sigma_y=\sqrt{\beta_y\varepsilon_y}=65.04~\mu$m. The DA $D$ is dimensionless.

For a sextupole-strength vector $\vect{u}$, define
\begin{equation}
      \begin{aligned}
      D_{\rm on}(\vect{u})&=D(0;\vect{u}),\\
      D_{\rm off}(\vect{u})&=
      \min\!\left\{D(+0.005;\vect{u}),D(-0.005;\vect{u})\right\}.
      \end{aligned}
      \label{eq:aperture-indicators}
\end{equation}
All optimization algorithms considered in this study are formulated as minimizers. Accordingly, the two objectives are defined as
\begin{equation}
      \vect{f}(\vect{u})=
      \begin{bmatrix}f_1(\vect{u})\\ f_2(\vect{u})\end{bmatrix}
      =
      \begin{bmatrix}-D_{\rm off}(\vect{u})\\-D_{\rm on}(\vect{u})\end{bmatrix}.
      \label{eq:objectives}
\end{equation}
The first objective rewards the smaller DA obtained from the two specified off-momentum launches, while the second rewards on-momentum DA. One function evaluation (FE) is counted for each submitted twelve-component vector $\vect{u}$. Each submission requests all three momentum scans and returns both objective values. Initialization submissions count toward the FE budget. Thus, the FE budget is measured by the number of submitted sextupole-strength configurations, rather than individual particle-tracking runs.
\section{SNP-GPEA for evaluation-limited aperture optimization}
\label{sec:method}

\subsection{Method overview}

Consider minimization of an expensive objective vector $\vect{f}(\vect{u})=(f_1(\vect{u}),\ldots,f_M(\vect{u}))^{\mathsf T}$ over $n_{\rm var}$ bounded decision variables. Here $\vect{u}$ denotes one candidate decision vector and $M$ is the number of objectives. In the SSMB problem, the entries of $\vect{u}$ are the twelve sextupole strengths in Eq.~\eqref{eq:decision-vector}, $n_{\rm var}=12$, and $M=2$. Equation~\eqref{eq:objectives} converts the two maximized DA indicators into minimization objectives. The population size is $N$, and at most $B$ submitted decisions may receive true objective evaluations.

SNP-GPEA is designed to decide which sextupole-strength vectors merit those limited evaluations. Its six cooperating mechanisms have distinct roles. A shared neural prior transfers objective trends among search regions. Local Gaussian-process (GP) residual models refine those trends and quantify local predictive uncertainty. Directional local search generates candidates targeting different trade-offs between on- and off-momentum dynamic apertures, while genetic variation promotes diversity in the decision space. Lower-confidence-bound (LCB) screening chooses the next evaluated batch by balancing predicted performance and uncertainty. Finally, evaluation feedback uses the new tracking results to update the models, local search widths, and requested trade-off directions. Only the selected batch consumes FE. Population survival uses true evaluated objectives with nondominated sorting and crowding distance from the nondominated sorting genetic algorithm II (NSGA-II)~\cite{Deb2002}.

\begin{figure*}[!tp]
    \centering
    \includegraphics[width=.8\linewidth]{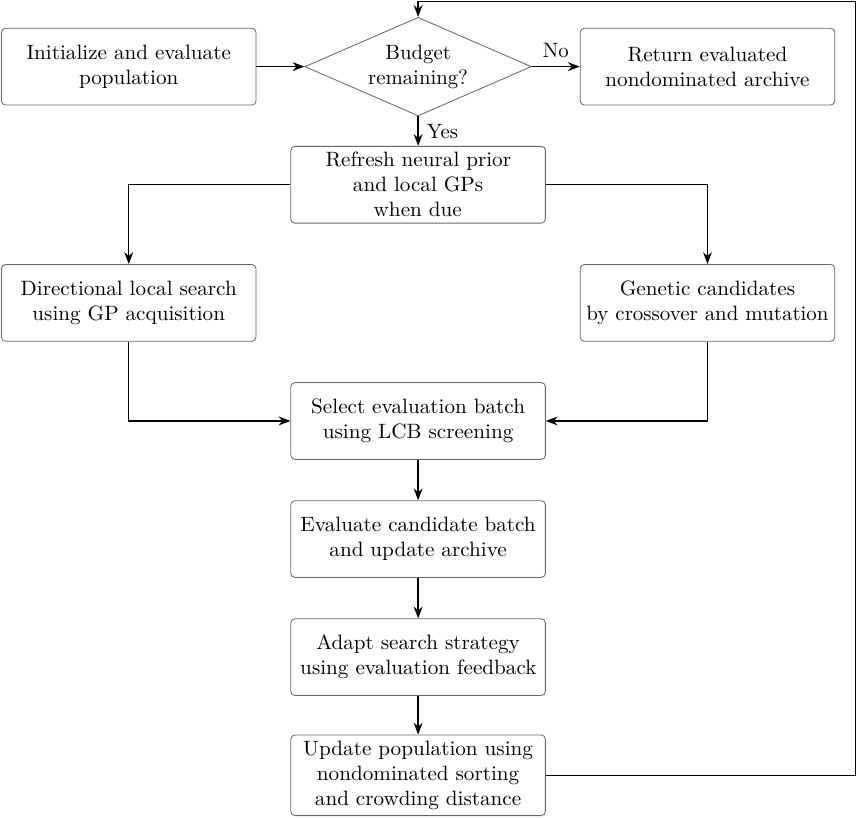}
    \caption{SNP-GPEA workflow. Shared-prior regional models guide directional and genetic candidates. LCB screening selects one batch for true evaluation, and the evaluated objectives update the archive, models, search widths, and trade-off directions.}
    \label{fig:workflow}
\end{figure*}

Figure~\ref{fig:workflow} shows how the modules share information, and Algorithm~\ref{alg:search} summarizes the complete loop.

\begin{algorithm*}[!tp]
    \caption{SNP-GPEA under a fixed submitted-FE budget}
    \label{alg:search}
    \small
    \begin{algorithmic}[1]
        \Require Population size $N$ and total submitted-FE budget $B\geq N$, with $B/N$ an integer
        \State Evaluate $N$ initial decisions and initialize the history and used budget $b\gets N$
        \While{$b<B$}
        \State Update the objective frame and bounded regional training queue
        \If{an initial, feedback-triggered, or periodic model refresh is due}
        \State Update the shared NN, decision-space regions, and local residual GPs
        \EndIf
        \State Generate directional local proposals and genetic candidates
        \State Select $N$ distinct candidates through LCB screening and completion
        \State Evaluate the selected batch, append observations, and set $b\gets b+N$
        \State Update regional widths, directions, and refresh signals from evaluation feedback
        \State Select $N$ survivors using evaluated nondomination rank and crowding distance
        \EndWhile
        \State \Return the cumulative evaluated nondominated archive
    \end{algorithmic}
\end{algorithm*}

\subsection{Shared neural prior and local GP residual models}

Each local region contains only a fraction of the evaluated sextupole configurations, so an isolated surrogate would not benefit from evaluations performed in other search regions. SNP-GPEA therefore trains a shared multi-output neural network (NN) on the accumulated evaluated data:
\begin{equation}
    \vect{h}(\vect{u}) =
    \bigl(h_1(\vect{u}),\ldots,
    h_M(\vect{u})\bigr)^{\mathsf T}.
    \label{eq:nn}
\end{equation}
The input is a decision vector, and $h_m$ predicts objective $f_m$. It does not predict a particle trajectory. The same NN supplies the mean trend to every region. Thus, a region exploring a new DA trade-off can use broad sextupole--objective relationships learned from other regions.
When the search moves to a group of sextupole settings with few nearby tracking results, the shared NN gives a first estimate of both apertures from the settings evaluated elsewhere in the same run.

The response of on- and off-momentum DA to a sextupole change can differ across decision space. The method therefore corrects the shared trend with local GP residual models.
If the shared NN overestimates the worst-case off-momentum DA near a set of sextupole strengths, the local GP uses tracking results from similar settings to correct the estimate for the next proposed adjustment. After every bounded decision coordinate is normalized to $[0,1]$, $k$-medoids~\cite{KaufmanRousseeuw1990} partitions the sampled decision space into $R$ neighborhoods indexed by $r=1,\ldots,R$. The reported experiments use $R=6$, and these six regions group nearby sextupole settings for modeling. Let $n_r$ denote the number of training samples assigned to region $r$. Their inputs form $U_r\in\mathbb{R}^{n_r\times n_{\rm var}}$: each of its $n_r$ rows is one evaluated sextupole-strength vector, and each of its $n_{\rm var}$ columns is one decision variable (twelve columns in the SSMB study). Sparse regions may borrow the nearest evaluated samples, so $U_r$ represents a local mathematical training neighborhood. Let $\bar f_{rm}$ and $s_{rm}>0$ be the sample mean and standard deviation of objective $m$ over these $n_r$ samples. For $m=1,\ldots,M$, define the standardized true target and weighted NN prior mean as
\begin{equation}
    \begin{aligned}
    y_{rm}(\vect{u})&=
    \frac{f_m(\vect{u})-\bar f_{rm}}{s_{rm}},\\
    \eta_{rm}(\vect{u})&=
    w_{rm}\frac{h_m(\vect{u})-\bar f_{rm}}{s_{rm}},
    \end{aligned}
    \label{eq:prior}
\end{equation}
where $w_{rm}\in[0,1]$ is the local prior weight.
For each region $r$ and objective $m$, the training vectors $\vect{y}_{rm}$ and $\vect{\eta}_{rm}(U_r)$ are formed by evaluating the standardized targets and weighted NN prior means, respectively, at all $n_r$ samples in $U_r$. An independent GP fits the residual vector $\vect{y}_{rm}-\vect{\eta}_{rm}(U_r)$ for each region and objective.

The GP posterior is transformed back to the objective scale as a mean $\mu_{rm}(\vect{u})$ and predictive standard deviation $\tau_{rm}(\vect{u})$. The posterior mean $\mu_{rm}(\vect{u})$ combines the shared NN trend with a local GP residual correction~\cite{Boltz2025}, while the predictive standard deviation $\tau_{rm}(\vect{u})$ quantifies uncertainty arising from limited regional training data. Region-specific length scales allow different sextupole components to have different local sensitivities. Bounding the regional training set sizes controls the cubic computational cost of GP training, even as the evaluated history continues to grow. \ref{app:implementation} specifies the prior-weight rule, kernel, posterior, region construction, and sample limits.

This two-scale representation is the first source of synergy: the NN shares information across regions, and the GPs specialize it locally without discarding predictive uncertainty. Within each region, the same $M$ objective models can be used across different DA trade-off directions. Adjusting these directions only requires rescoring existing predictions, without refitting the models or performing additional tracking evaluations.

\subsection{Directional local search and genetic variation}

A single scalar objective would emphasize only one compromise between $D_{\rm on}$ and $D_{\rm off}$. SNP-GPEA instead creates local tasks for several objective-space directions.
In the SSMB ring, each direction guides adjustments to the sextupole strengths near an evaluated setting. The different directions let the search pursue a larger on-momentum DA, a larger worst-case off-momentum DA, or a more favorable balance between the two. At offspring generation $t$, let $\vect{z}^{\min}_t$ and $\vect{z}^{\max}_t$ be the componentwise lower and upper envelopes of the current evaluated population. Their difference, with a small positive floor, defines the objective scale $\vect{s}_t$. A reference point $\vect{q}_t$ is placed below $\vect{z}^{\min}_t$ in the minimization objective space. For a direction $\vect{d}$ with $d_m>0$ and $\sum_{m=1}^{M}d_m=1$, the augmented achievement scalarizing function (ASF) is~\cite{Knowles2006}
\begin{equation}
    A(\vect{v};\vect{d})=
    \max_{1\leq m\leq M}
    \frac{v_m-q_{tm}}{s_{tm}d_m}
    +\rho\sum_{m=1}^{M}
    \frac{v_m-q_{tm}}{s_{tm}d_m},
    \label{eq:asf}
\end{equation}
where $\vect{v}\in\mathbb{R}^{M}$ is an objective-like vector in the common minimization frame. During candidate generation, $\vect{v}$ is the LCB prediction $\vect{\alpha}(\vect{u})$ defined below. During feedback, it is a vector of evaluated objectives. The direction vector $\vect{d}$ is normalized so that its components sum to one. Their relative magnitudes determine the trade-off between objectives. The maximum term controls the principal directional score. The coefficient $\rho>0$ weights the additive augmentation: as $\rho$ approaches zero the score approaches the directional maximum term, whereas a larger $\rho$ gives the sum across objectives more influence.

The local tasks use three types of direction. A parent-derived direction is the positive, scaled ray from $\vect{q}_t$ to the evaluated objective vector of the selected parent. Its components are floored and then normalized to sum to one. It therefore refines a trade-off already represented by the population. For sparse-direction tasks, the current population is associated with a fixed set of positive reference directions in the scaled objective frame. A direction with low occupancy is selected, and the current point with the best ASF score along that direction becomes its parent. This guides the search toward underrepresented regions of the Pareto front. For each objective, an extreme-objective task selects the individual with the smallest current objective value as its parent and directly minimizes the corresponding scaled LCB component, maintaining search pressure toward the extremes of the Pareto front. However, stalled reference directions are temporarily excluded from task selection to avoid repeated unproductive searches, and will be reactivated after a cooldown period.

Each task searches a parent-centered box clipped to the global sextupole bounds. The box width combines the observed regional range, the spread of nearby data, and an evaluation-feedback multiplier. The admissible candidate obtained by minimizing the surrogate ASF within this box is termed a directional proposal. It targets the specified DA trade-off within a search region whose width is informed by local observations and evaluation feedback.

Because directional optimization intentionally searches near selected parents, a complementary genetic pool broadens the candidate set through cross-region crossover and multiscale Gaussian mutation. Crossover combines information from different decision-space regions, while several mutation scales generate both short and long moves in the twelve sextupole strengths. Genetic candidates preserve diversity and can connect trade-off regions not covered by a current local box. They compete with directional proposals for the same FE batch.
In the ring model, crossover and mutation can propose combinations of sextupole strengths beyond a given parent's search box. The resulting candidate pool covers a wider variety of lattice settings, giving the search a chance to explore strength combinations that may offer different aperture trade-offs. Neither source receives evaluations automatically.

\subsection{LCB screening under a fixed FE budget}

The directional and genetic mechanisms deliberately produce a candidate
pool much larger than the batch of $N$ candidates that can
be evaluated. For a candidate assigned to region $r$, SNP-GPEA forms the componentwise LCB vector~\cite{Srinivas2012}
\begin{equation}
    \alpha_m(\vect{u})=
    \mu_{rm}(\vect{u})-\kappa\tau_{rm}(\vect{u}),
    \qquad m=1,\ldots,M,
    \label{eq:lcb}
\end{equation}
where $\kappa\geq0$ controls the exploration--exploitation balance. For the SSMB objectives in Eq.~\eqref{eq:objectives}, a small posterior mean favors a larger predicted DA. Subtracting $\kappa\tau_{rm}$ also lowers the LCB of an uncertain candidate, so such candidates retain an opportunity for exploratory evaluation.
A sextupole setting with uncertain aperture estimates can therefore merit a full tracking evaluation if it might offer a useful balance of the two DAs in a poorly sampled part of the search space. Giving these settings a chance to be tracked helps make the search more robust to inaccurate DA predictions in regions with few evaluated sextupole settings. Parent-derived and sparse-direction tasks minimize $A(\vect{\alpha}(\vect{u});\vect{d})$, whereas extreme-objective tasks minimize the corresponding scaled LCB component. All directional and genetic candidates are then compared using the same objective-wise LCB vectors.

Screening proceeds in three stages. First, the candidate with the smallest LCB in each objective is retained so that the endpoints of the predicted front are not lost. Second, candidates are assigned to reference directions in the scaled objective frame. Directions with fewer population members are given higher priority to improve coverage. Within each selected direction, candidates are ordered first by their LCB nondomination rank and then by their Euclidean distance from the reference point in the scaled objective space. Third, the remaining batch positions are filled by LCB nondomination rank and crowding distance.

The first stage protects objective extremes, the second addresses gaps in front coverage, and the third favors predicted convergence while retaining diversity. GP uncertainty enters every stage through the LCB.
In the ring study, these rules allocate tracking slots to settings that may give the largest on-momentum or worst-case off-momentum DA, as well as to settings that may fill gaps among the known aperture pairs. Duplicate removal and a surrogate-scored completion pool ensure a full batch of $N$ admissible decisions, while candidates with unavailable predictions can serve as unscreened fallbacks. \ref{app:search-settings} gives the numerical settings.

\subsection{Evaluation feedback}

The effectiveness of surrogate predictions depends on how well new tracking results are used to guide subsequent search steps.
When a proposed sextupole adjustment makes little progress on its intended aperture trade-off, the tracked DA pair helps decide whether the predictions for similar settings need correction or the next local task should explore a different balance of the two apertures. This feedback helps focus the remaining FE budget on sextupole settings with greater potential to improve the aperture trade-offs. For evaluated local proposal $i$, let $r_i$ be its assigned region and let $\mu_{r_i m}^{\rm pre}$ and $\tau_{r_i m}^{\rm pre}$ be the predictions saved before evaluation. The scale-free prediction discrepancy is
\begin{equation}
    e_i=\max_{1\leq m\leq M}
    \frac{|f_m(\vect{u}_i)-\mu_{r_i m}^{\rm pre}(\vect{u}_i)|}
    {\max\{\tau_{r_i m}^{\rm pre}(\vect{u}_i),
        \epsilon_{\rm err}s_{tm}\}},
    \label{eq:error}
\end{equation}
where $\epsilon_{\rm err}>0$ supplies an objective-scale floor. If the conditional GP uncertainty is zero or very small, this floor prevents the standardized prediction discrepancy from becoming arbitrarily large when the GP predictive standard deviation is close to zero. Multiplication by $s_{tm}$ gives the floor the scale of objective $m$. The comparison always uses a genuinely new objective value and the prediction saved before that value entered the training data.

After true evaluation, each local proposal is compared with its parent using the reference point, objective scale, and direction saved when the proposal was created. The outcome is then processed in a fixed order. First, an improvement in the task-specific scalar score larger than the specified tolerance is labeled progress and takes precedence over the error test. Sustained regional progress expands the search-width multiplier so that later tasks can explore a larger neighborhood. Second, if there is no such improvement and $e_i$ exceeds the discrepancy threshold, the outcome is labeled model error. Repeated errors contract the width multiplier, and a sufficiently high batch error fraction requests a refresh of the shared NN and regional GPs. Third, if the prediction error is acceptable but the local optimization fails, the outcome is classified as a numerical failure and does not affect the search width. Here, numerical failure refers to a negative solver exit flag; an admissible fallback candidate may still be evaluated. Otherwise, the absence of improvement is treated as directional stagnation. When the prediction discrepancy is within tolerance but no improvement is obtained, the search direction is reassigned without contracting the region.

In addition to feedback-triggered updates, the surrogate models are refreshed periodically as new evaluations accumulate. If the local optimizer fails to produce an admissible candidate, a surrogate-scored fallback pool provides an alternative without requiring additional true evaluations during candidate generation.

Overall, evaluation feedback determines whether to update the surrogate models, adjust regional search widths, or reassign search directions. After every batch, only true objective values update the population and the cumulative nondominated archive. Consequently, the same expensive evaluations both form the reported Pareto front and improve subsequent model and search decisions.

One FE is counted for every submitted decision, including initialization. Directional and genetic candidates share the same budget. NN/GP fitting, surrogate prediction, acquisition optimization, and rejected candidates do not consume FE. All reported cutoffs contain complete evaluated batches.
\section{Experiments and results}
\label{sec:protocol}
\label{sec:results}

\subsection{Comparison algorithms}

SNP-GPEA is compared with the nondominated sorting genetic algorithm II (NSGA-II)~\cite{Deb2002}, the neural network-based multiobjective genetic algorithm (NBMOGA)~\cite{Wan2020}, and the multiobjective multi-\allowbreak generation Gaussian process optimizer (MG-GPO)~\cite{Huang2019,Song2020}. These methods provide one evolutionary baseline using direct evaluations and two surrogate-assisted baselines used in nonlinear beam-dynamics optimization. NSGA-II uses the PlatEMO implementation~\cite{Tian2017}. The MATLAB MG-GPO implementation uses mutation/crossover candidate generation and constant-mean GP screening, following Ref.~\cite{Huang2019}. NBMOGA periodically retrains a multiobjective NN and filters genetic candidates as in Ref.~\cite{Wan2020}. Population survival in all four methods uses true evaluated objective values.

\begin{table*}[!tp]
    \tablestyle
    \caption{Candidate generation and selection for true evaluation in the four algorithms.}
    \label{tab:algorithms}
    \begin{tabularx}{\linewidth}{@{}l>{\raggedright\arraybackslash}X@{}}
        \toprule
        Algorithm & Candidate generation and evaluation selection                                                                                        \\
        \midrule
        NSGA-II   & Rank/crowding tournaments, simulated binary crossover, and polynomial mutation, with every offspring evaluated directly.             \\
        MG-GPO    & Constant-mean GPs screen mutation and crossover candidates by LCB rank and crowding distance.                                        \\
        NBMOGA    & A multiobjective NN predicts objective values for genetic candidates. Predicted rank and crowding filter the pool before evaluation. \\
        SNP-GPEA  & A shared NN prior and local GP residuals guide directional and genetic candidates, followed by uncertainty-aware LCB screening.      \\
        \bottomrule
    \end{tabularx}
\end{table*}

\subsection{Runs and evaluation budgets}

For every run index, the algorithms receive the same initial decision matrix generated with the same initialization seed. They also use the same problem dimension, population size, variable bounds, physical or analytical evaluator, and submitted-FE cutoff. Algorithm-specific operators and surrogate parameters follow their stated implementations and are listed in \ref{app:comparison-settings}. After initialization, each algorithm generates candidates using its own search operators and random number streams.

The analytical benchmark study uses 30 runs per algorithm, a population of $N=500$, and 20 offspring generations, giving 10,500 FE including initialization. The ablation study uses 12 runs per configuration with the same population and FE cutoff. The SSMB study uses six runs per algorithm, $N=128$, and 150 offspring generations, giving 19,328 FE including initialization. Repeated runs are used to assess variability across different initial populations~\cite{Campelo2019}.

All performance indicators are calculated from the true objective values stored in cumulative evaluation archives. Surrogate predictions affect candidate selection but never enter a reported Pareto front, hypervolume, inverted generational distance, or aperture score. The same data-processing procedures are applied to the benchmark reference fronts, initial populations, saved SSMB evaluation batches, and archive records across all algorithms.

The accompanying MATLAB package includes the SNP-GPEA source code. The reported benchmark implementation requires PlatEMO v4.16~\cite{PlatEMO416,Tian2017}. Repository access information is provided in the Data and code availability statement.
\subsection{Analytical benchmark validation}
\label{sec:benchmark-results}

The analytical study uses the Deb--Thiele--Laumanns--Zitzler (DTLZ) and Zitzler--Deb--Thiele (ZDT) multiobjective test suites~\cite{Deb2005,Zitzler2000}. The selected two-objective problems are DTLZ2--4, DTLZ6--7, and ZDT1--4, and ZDT6, each with 30 decision variables. These problems have known Pareto fronts and cover diverse front geometries, disconnected fronts, multimodal landscapes, and biased mappings. Each algorithm uses 30 runs, with the same initial decision matrix for all algorithms at a given seed. The common cutoff is 10,500 FE, comprising 500 initialization evaluations and 20 complete offspring generations.

Let $\mathcal{A}$ be an evaluated nondominated archive and $\mathcal{P}^{\star}$ a sample of the theoretical Pareto front. Inverted generational distance (IGD)~\cite{Ishibuchi2015IGD} is
\begin{equation}
    \operatorname{IGD}(\mathcal{A},\mathcal{P}^{\star})=
    \frac{1}{|\mathcal{P}^{\star}|}
    \sum_{\vect{z}\in\mathcal{P}^{\star}}
    \min_{\vect{a}\in\mathcal{A}}
    \|\vect{z}-\vect{a}\|_2 .
    \label{eq:igd}
\end{equation}
Here, \(|\mathcal{P}^{\star}|\) denotes the number of sampled points on the theoretical Pareto front. IGD is the mean distance from the sampled theoretical Pareto front to its nearest evaluated archive point, in the original objective units. A smaller IGD indicates better convergence to and coverage of the theoretical Pareto front. All algorithms use the same set of reference-front samples.

Table~\ref{tab:bench} reports the final arithmetic means and sample standard deviations. SNP-GPEA gives the lowest mean IGD on nine of the ten selected problems. The improvements are especially clear on DTLZ2, DTLZ6, DTLZ7, ZDT2, and ZDT6. For example, its mean IGD on DTLZ6 is $0.594$, compared with $7.07$ for MG-GPO, and its DTLZ7 mean is $9.73\times10^{-4}$, compared with $2.82\times10^{-2}$ for MG-GPO. On these nine problems, the results show strong front proximity and coverage within the common FE budget.

\begin{table*}[!b]
    \tablestyle
    \caption{Benchmark IGD at 10,500 FE: arithmetic mean $\pm$ sample standard deviation over 30 runs. The same seed and initial decision matrix are used across algorithms for each run index.}
    \label{tab:bench}
\begin{tabular}{@{}lrrrr@{}}
\toprule
Problem & NSGA-II & MG-GPO & NBMOGA & SNP-GPEA\\
\midrule
DTLZ2 & $0.0911 \pm 0.0091$ & $0.00782 \pm 0.0019$ & $0.0579 \pm 0.015$ & $\mathbf{0.00167 \pm 0.00099}$\\
DTLZ3 & $546 \pm 67$ & $\mathbf{457 \pm 63}$ & $508 \pm 50$ & $530 \pm 63$\\
DTLZ4 & $0.118 \pm 0.011$ & $0.0879 \pm 0.028$ & $0.132 \pm 0.024$ & $\mathbf{0.0418 \pm 0.0082}$\\
DTLZ6 & $11.2 \pm 0.43$ & $7.07 \pm 0.88$ & $7.85 \pm 0.83$ & $\mathbf{0.594 \pm 0.52}$\\
DTLZ7 & $0.566 \pm 0.042$ & $0.0282 \pm 0.01$ & $0.176 \pm 0.029$ & $\mathbf{0.000973 \pm 0.00012}$\\
ZDT1 & $0.247 \pm 0.022$ & $0.0164 \pm 0.0041$ & $0.0834 \pm 0.016$ & $\mathbf{0.00128 \pm 0.00013}$\\
ZDT2 & $0.462 \pm 0.053$ & $0.0353 \pm 0.011$ & $0.147 \pm 0.11$ & $\mathbf{0.000774 \pm 2.4\times 10^{-5}}$\\
ZDT3 & $0.184 \pm 0.012$ & $0.00928 \pm 0.0021$ & $0.0952 \pm 0.019$ & $\mathbf{0.00159 \pm 0.0006}$\\
ZDT4 & $102 \pm 11$ & $116 \pm 13$ & $98.5 \pm 9.6$ & $\mathbf{75.4 \pm 16}$\\
ZDT6 & $4.84 \pm 0.12$ & $2.62 \pm 0.22$ & $3.74 \pm 0.17$ & $\mathbf{0.0616 \pm 0.057}$\\
\bottomrule
\end{tabular}
    \tablenotes{Bold indicates the smallest mean in each row. Smaller IGD indicates better proximity to and coverage of the theoretical Pareto front.}
\end{table*}

DTLZ3 is the exception at the final budget. MG-GPO gives a lower mean IGD of $456.9\pm62.6$, compared with $530.1\pm62.7$ for SNP-GPEA. However, SNP-GPEA makes faster early progress and has the lowest mean IGD from generations 2 through 11. At generation 3 (2000 FE), SNP-GPEA achieves a mean IGD of 1197.8, which is 22.6\% lower than the best comparator value of 1546.9, attained by NBMOGA and NSGA-II. DTLZ3 has a highly multimodal radial term with many local Pareto fronts~\cite{Deb2005}. One possible explanation is that local surrogate refinement enables rapid early progress within sampled basins, while further improvement requires moving between basins.

\begin{figure*}[!tp]
    \centering
    \includegraphics[width=.91\linewidth]{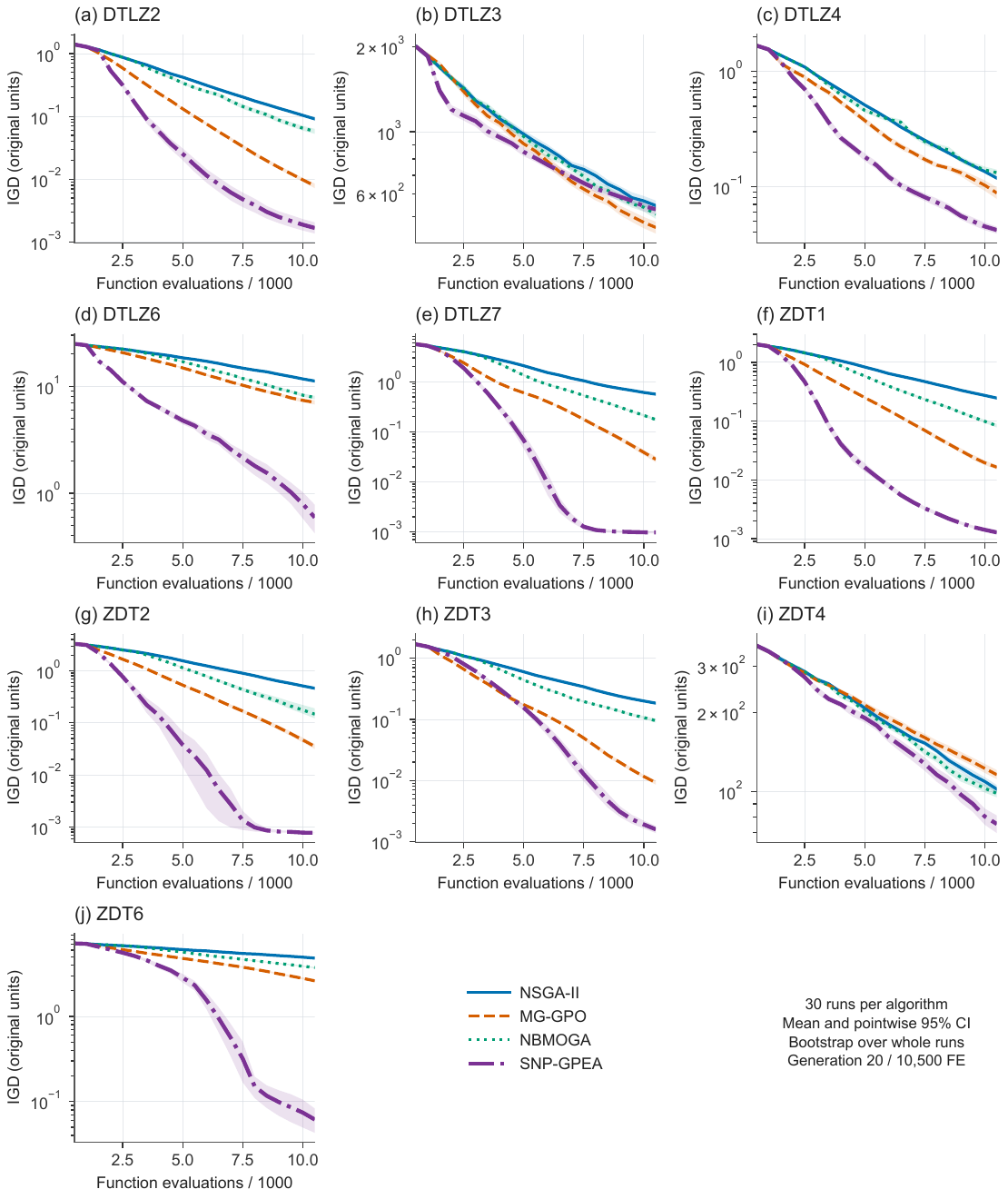}
    \caption{Archive IGD through generation 20 for (a)--(e) DTLZ2, DTLZ3, DTLZ4, DTLZ6, and DTLZ7 and (f)--(j) ZDT1, ZDT2, ZDT3, ZDT4, and ZDT6. Lines connect 500-FE checkpoints and bands are pointwise 95\% percentile bootstrap intervals~\cite{EfronTibshirani1993} of the arithmetic mean over 30 runs, obtained from 12,000 whole-run resamples. Initialization contributes 500 FE. The ordinate is logarithmic.}
    \label{fig:bench}
\end{figure*}

Figure~\ref{fig:bench} shows the evolution of archive IGD as the number of FE increases, illustrating how the evaluated solutions progressively approach the theoretical Pareto fronts. On DTLZ6, SNP-GPEA reduces its mean IGD from 6.37 at 4000 FE to 0.594 at the final cutoff of 10,500 FE. Similarly, on DTLZ7, the mean IGD decreases from 0.0263 at 5500 FE to $9.73\times10^{-4}$ at 10,500 FE. The ZDT results show similar trends, with IGD continuing to decrease as more evaluations become available. These results demonstrate that SNP-GPEA achieves substantial early progress while maintaining improvements in convergence and front coverage throughout the evaluation budget.

\begin{figure*}[!b]
    \centering
    \includegraphics[width=\linewidth]{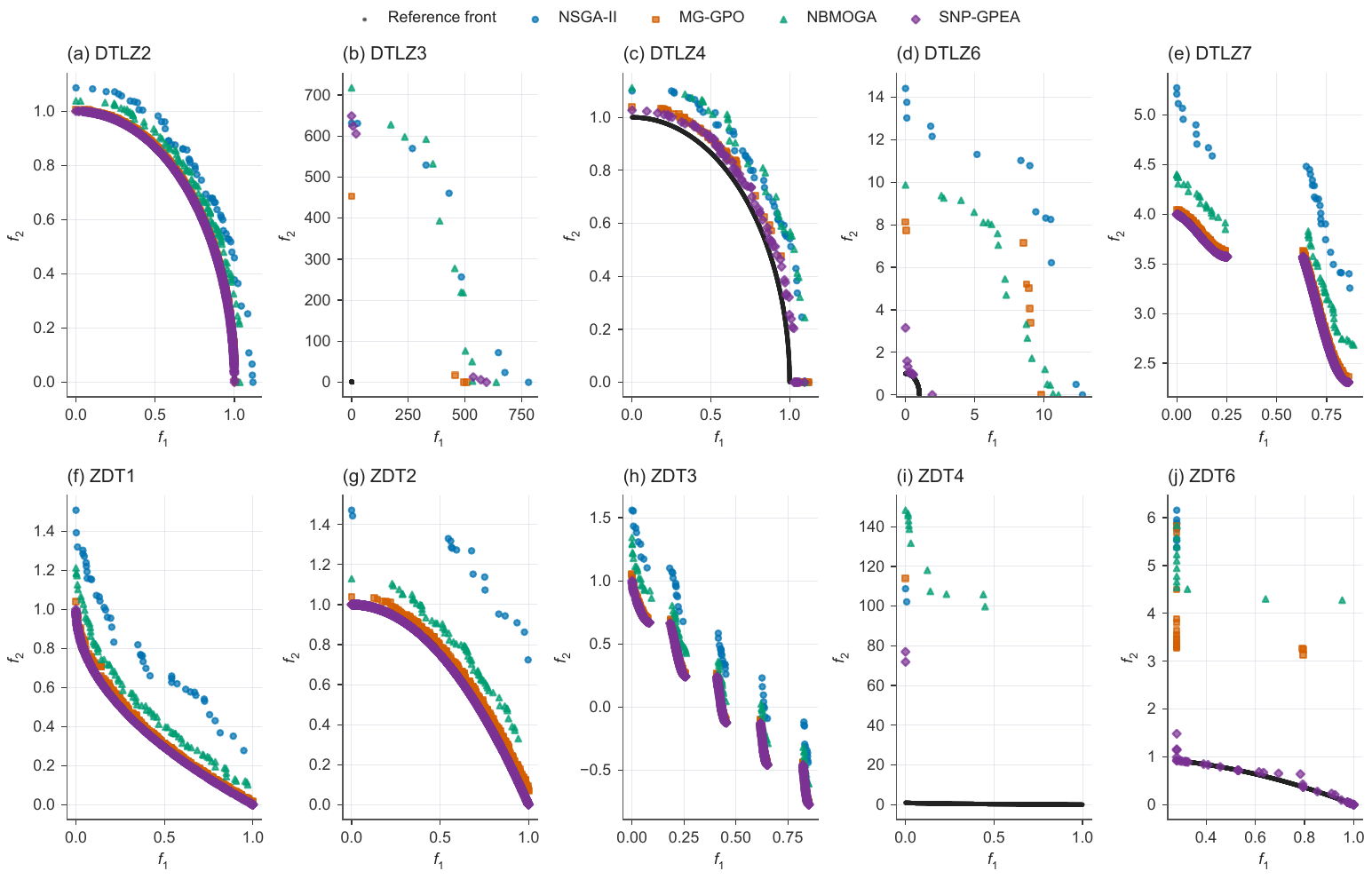}
    \caption{Representative evaluated benchmark fronts at 10,500 FE: (a)--(e) DTLZ2, DTLZ3, DTLZ4, DTLZ6, and DTLZ7 and (f)--(j) ZDT1, ZDT2, ZDT3, ZDT4, and ZDT6. For each method and problem separately, the displayed archive is the run with the 15th-lowest final IGD among the 30 runs. Black points sample the theoretical Pareto front. Algorithm markers show all evaluated nondominated points.}
    \label{fig:bench-fronts}
\end{figure*}

Figure~\ref{fig:bench-fronts} complements these IGD results by showing the distribution of evaluated nondominated solutions at the final budget. For continuous curved fronts such as DTLZ2 and DTLZ4, the SNP-GPEA solutions closely follow the theoretical Pareto front and remain distributed along the curve rather than concentrating near one objective extreme. For disconnected fronts such as DTLZ7 and ZDT3, the evaluated archives cover multiple separated segments of the theoretical front, indicating that the algorithm can identify distinct trade-off regions. Together, the IGD histories and final front distributions provide complementary evidence of the convergence and diversity achieved by SNP-GPEA under the fixed FE budget.

\subsection{Ablation study}
\label{sec:ablation}

The ablation study evaluates the contributions of the key modeling and proposal-generation components on five DTLZ benchmark problems: DTLZ2, DTLZ3, DTLZ4, DTLZ6, and DTLZ7. Each configuration uses 12 runs and 10,500 FE, with the same seed, initial population, and common search parameters for a given run index. Configuration F is the full method with a shared NN prior, six regional residual models (one GP model per objective), directional local proposals, genetic variation, and LCB screening. Configuration A removes only the shared NN prior while retaining the GP residual models in all six regions. Configuration B retains the shared prior but replaces the six regional residual models with one residual GP per objective with a capped training-set size. Configuration C retains the full two-scale surrogate and genetic pool but removes the directional local proposals. All other settings are held fixed.

Table~\ref{tab:ablation-igd} shows that F has the lowest mean final IGD on all five problems. Relative to F, A tests the value of sharing a global trend across regions, whereas B tests the value of correcting that trend with region-specific residual models. Both changes increase the mean IGD on every problem, although the magnitude of the increase varies across problems. This result is consistent with the two-scale design in Section~\ref{sec:method}: the NN communicates information across the sampled space, while the regional GPs resolve local response changes and supply local uncertainty.

Configuration C tests the contribution of directional local proposals while retaining the full surrogate architecture and genetic candidate generation. Its higher mean IGD shows that using the same surrogate only to screen genetic candidates is less effective than also optimizing direction-specific proposals in these tests. The performance gap is particularly pronounced on DTLZ6 and DTLZ7, whereas DTLZ3 exhibits a different ranking of the ablated configurations.

Taken together, the benchmark ablations support the intended sequence of global trend sharing, regional correction, and directed proposal generation within one evaluation-limited search loop.

\begin{table*}[!tp]
    \tablestyle
    \setlength{\tabcolsep}{4pt}
    \caption{Ablation-study IGD at 10,500 FE: arithmetic mean $\pm$ sample standard deviation over 12 runs per configuration.}
    \label{tab:ablation-igd}
\begin{tabular}{@{}lrrrr@{}}
\toprule
Problem (multiplier) & F & A & B & C\\
\midrule
DTLZ2 ($10^{-3}$) & $\mathbf{2.21 \pm 1.06}$ & $26.35 \pm 10.73$ & $5.40 \pm 1.48$ & $29.95 \pm 7.67$\\
DTLZ3 & $\mathbf{497.4 \pm 85.7}$ & $528.0 \pm 47.0$ & $620.7 \pm 62.7$ & $538.3 \pm 48.8$\\
DTLZ4 ($10^{-2}$) & $\mathbf{4.216 \pm 0.770}$ & $11.681 \pm 2.902$ & $6.956 \pm 1.356$ & $12.160 \pm 1.461$\\
DTLZ6 & $\mathbf{1.879 \pm 0.827}$ & $2.213 \pm 1.303$ & $3.559 \pm 1.214$ & $10.237 \pm 0.815$\\
DTLZ7 ($10^{-3}$) & $\mathbf{0.918 \pm 0.010}$ & $0.991 \pm 0.054$ & $1.006 \pm 0.107$ & $97.447 \pm 12.123$\\
\bottomrule
\end{tabular}
    \tablenotes{Bold indicates the lowest mean in each row. Row multipliers apply to both means and standard deviations. F: full method; A: without the shared NN prior; B: one capped GP per objective; C: without directional local proposals.}
\end{table*}

\subsection{SSMB ring optimization}
\label{sec:ring-results}

The SSMB study uses six initial-population seeds. For each seed, all four algorithms receive the same 128 initial decisions, sampled independently and uniformly over the full interval $[-1500,1500]~\mathrm{m}^{-3}$ for each of the twelve sextupole components. With $N=128$, the common cutoff of 19,328 submitted FE consists of initialization and 150 complete offspring generations.

\subsubsection{Pareto-front quality at fixed FE}

For an evaluated nondominated aperture archive $\mathcal{A}$, define hypervolume (HV)~\cite{Zitzler2003} relative to the fixed reference $(0,0)$ by
\begin{equation}
    \operatorname{HV}(\mathcal{A})=
    \lambda_2\!\left(
    \bigcup_{(d_{\rm off},d_{\rm on})\in\mathcal{A}}
        [0,d_{\rm off}]\times[0,d_{\rm on}]
    \right),
    \label{eq:hv}
\end{equation}
where $\lambda_2$ denotes two-dimensional area in the
$(D_{\rm off},D_{\rm on})$ objective plane. A larger HV means that the evaluated Pareto front reaches larger aperture values, covers a broader range of trade-offs, or both.

\begin{figure*}[!tp]
    \centering
    \widegraphic{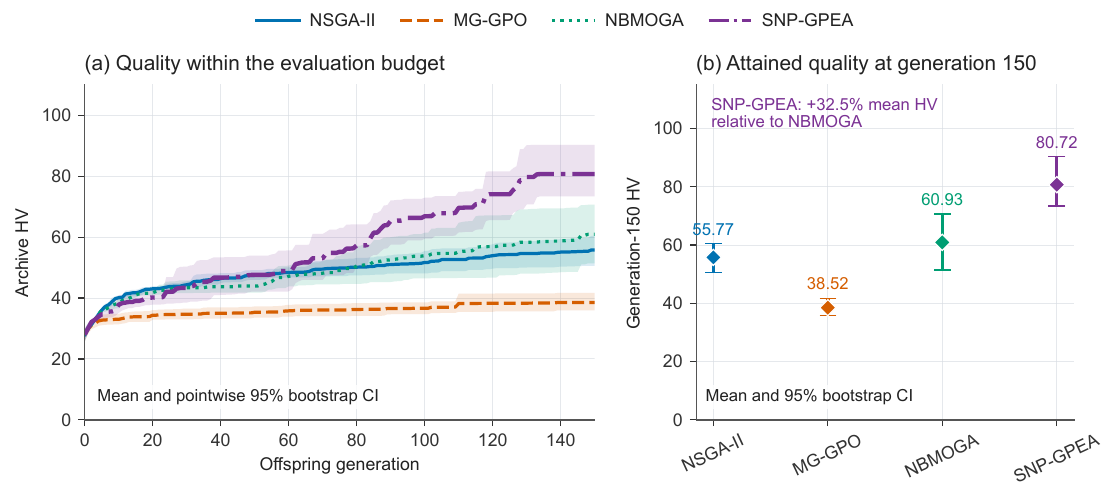}
    \caption{Ring archive HV through generation 150 (19,328 submitted FE). (a) Arithmetic means over six runs, using the same six initial-population seeds for every algorithm, with pointwise 95\% bootstrap intervals from 12,000 whole-run resamples. (b) Final arithmetic means with pointwise 95\% bootstrap intervals from 20,000 resamples. The percentage is the increase in mean HV relative to NBMOGA.}
    \label{fig:da-convergence}
\end{figure*}

At 19,328 FE, SNP-GPEA achieves a mean HV of $80.72$, compared with $60.93$ for NBMOGA, $55.77$ for NSGA-II, and $38.52$ for MG-GPO. The difference between the first two means is $19.80$, corresponding to a 32.5\% increase in mean archive HV relative to NBMOGA. SNP-GPEA has the larger HV in each of the six runs. Figure~\ref{fig:da-convergence} also shows continued use of the budget: its mean HV rises from $55.18$ at generation 75 to $80.72$ at generation 150. At generation 100, after 12,928 FE, its observed mean is already $66.85$.

For run index $k$ and comparator $c$, the HV gain is
\begin{equation}
    \Delta\operatorname{HV}_{k,c}=
    \operatorname{HV}_{k,\mathrm{SNP\text{-}GPEA}}
    -\operatorname{HV}_{k,c}.
    \label{eq:hv-gain}
\end{equation}
A positive value means that SNP-GPEA dominates a larger objective-space area for the same initial-population seed and FE cutoff. A larger positive value means a larger absolute HV advantage over that comparator. Table~\ref{tab:ring-paired-hv} reports the six differences. Their means are $24.95$ over NSGA-II, $42.20$ over MG-GPO, and $19.80$ over NBMOGA.

\begin{table}[!htbp]
    \tablestyle
    \caption{Archive-HV gains at 19,328 submitted FE. Each entry is SNP-GPEA HV minus comparator HV for the same initial-population seed.}
    \label{tab:ring-paired-hv}
\begin{tabular}{@{}lrrr@{}}
\toprule
Run & NSGA-II & MG-GPO & NBMOGA\\
\midrule
1 & 18.05 & 33.56 & 2.82\\
2 & 22.00 & 44.69 & 23.32\\
3 & 20.07 & 32.95 & 12.18\\
4 & 13.14 & 32.68 & 26.31\\
5 & 19.35 & 41.38 & 30.98\\
6 & 57.10 & 67.95 & 23.17\\
\midrule
Mean gain & 24.95 & 42.20 & 19.80\\
95\% interval & [16.63, 38.45] & [34.37, 53.36] & [11.69, 26.82]\\
\bottomrule
\end{tabular}
    \tablenotes{Positive values favor SNP-GPEA. Pointwise 95\% percentile bootstrap intervals for the mean use 20,000 resamples of the six corresponding within-seed differences, calculated separately for each comparator.}
\end{table}

\begin{figure*}[!tp]
    \centering
    \widegraphic{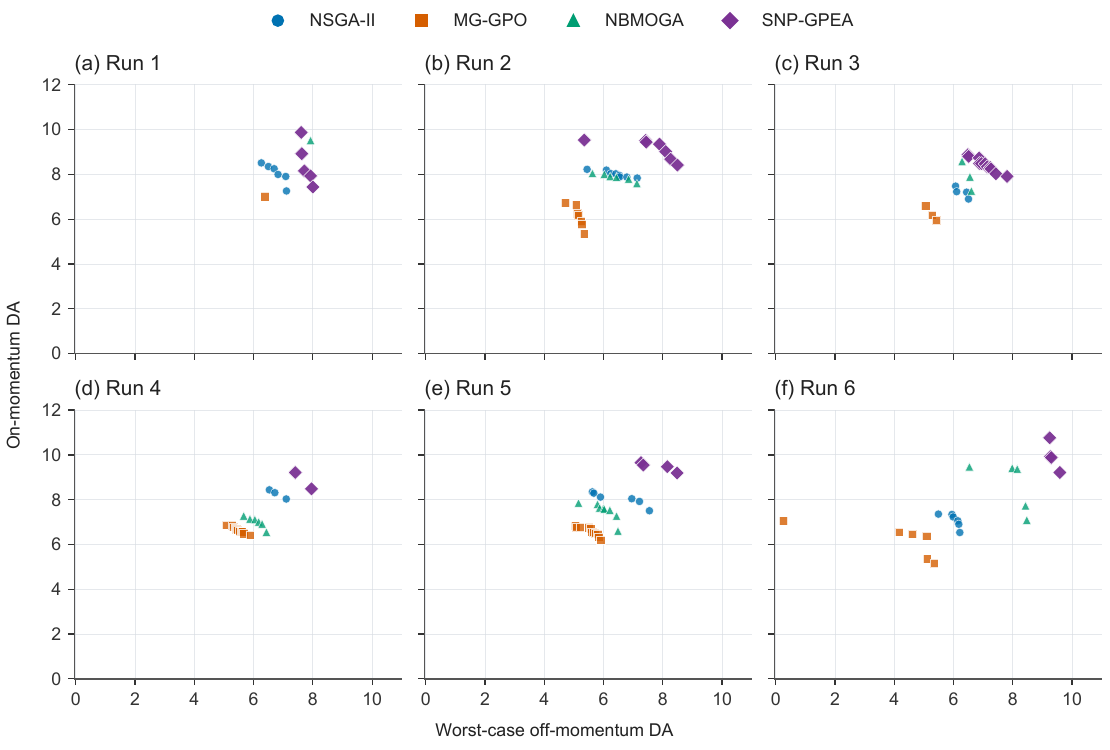}
    \caption{Evaluated nondominated aperture pairs through 19,328 FE for all six runs. The run number refers to a common initial-population seed across algorithms. All points in each final cumulative nondominated archive are plotted on common axes. Purple diamonds denote SNP-GPEA. Each pair gives $D_{\rm off}$ and $D_{\rm on}$ for one evaluated sextupole-strength vector.}
    \label{fig:da-fronts}
\end{figure*}

Figure~\ref{fig:da-fronts} displays the evaluated nondominated aperture pairs themselves. Each point is one truly evaluated sextupole vector, so its horizontal and vertical coordinates are achieved together. Across the six seeds, the SNP-GPEA fronts extend farther toward the upper right, indicating better convergence toward larger values of both aperture objectives. They also cover a wider range of trade-offs, including balanced solutions and those favoring one objective over the other. The larger HV therefore reflects improvement in both front quality and trade-off coverage rather than one isolated design.

\subsubsection{Joint aperture-target attainment and design preferences}

The HV metric in Section 4.5.1 provides an overall measure of Pareto-front quality~\cite{Zitzler2003}, but it does not directly show whether the obtained solutions can satisfy specific aperture requirements or how a preferred lattice configuration can be selected. In practical storage-ring design, a sextupole configuration may need to provide sufficiently large on-momentum and off-momentum dynamic apertures simultaneously, while different design priorities may favor different compromises between the two~\cite{Yang2011}. We therefore examine the evaluated solutions from two complementary perspectives. First, joint aperture-target attainment measures how consistently both aperture requirements can be satisfied by the same configuration across repeated optimization runs~\cite{GrunertDaFonseca2001}. Second, preference-based scoring identifies suitable configurations when different relative importance is assigned to the two apertures. Both analyses use the previously evaluated solutions and require no additional function evaluations.

For each algorithm and target pair $(t_{\rm off},t_{\rm on})$, define the observed attainment count~\cite{Fonseca2011EAF}
\begin{equation}
    K(t_{\rm off},t_{\rm on})=
    \sum_{k=1}^{6}\mathbf{1}\!\left\{
    \begin{aligned}
    &\exists\,\vect{u}\in\mathcal{H}_k:\\
    &D_{\rm off}(\vect{u})\geq t_{\rm off},\\
    &D_{\rm on}(\vect{u})\geq t_{\rm on}
    \end{aligned}
    \right\},
    \label{eq:attainment-count}
\end{equation}
where $\mathcal{H}_k$ is the complete evaluated history of run $k$ and $\mathbf{1}\{\cdot\}$ is an indicator. Both inequalities must be satisfied by the same evaluated sextupole vector within a run. The descriptive threshold $K\geq5$ allows one of the six observed runs not to attain a target, while $K=6$ identifies targets attained in every observed run.

\begin{figure*}[!tp]
    \centering
    \widegraphic{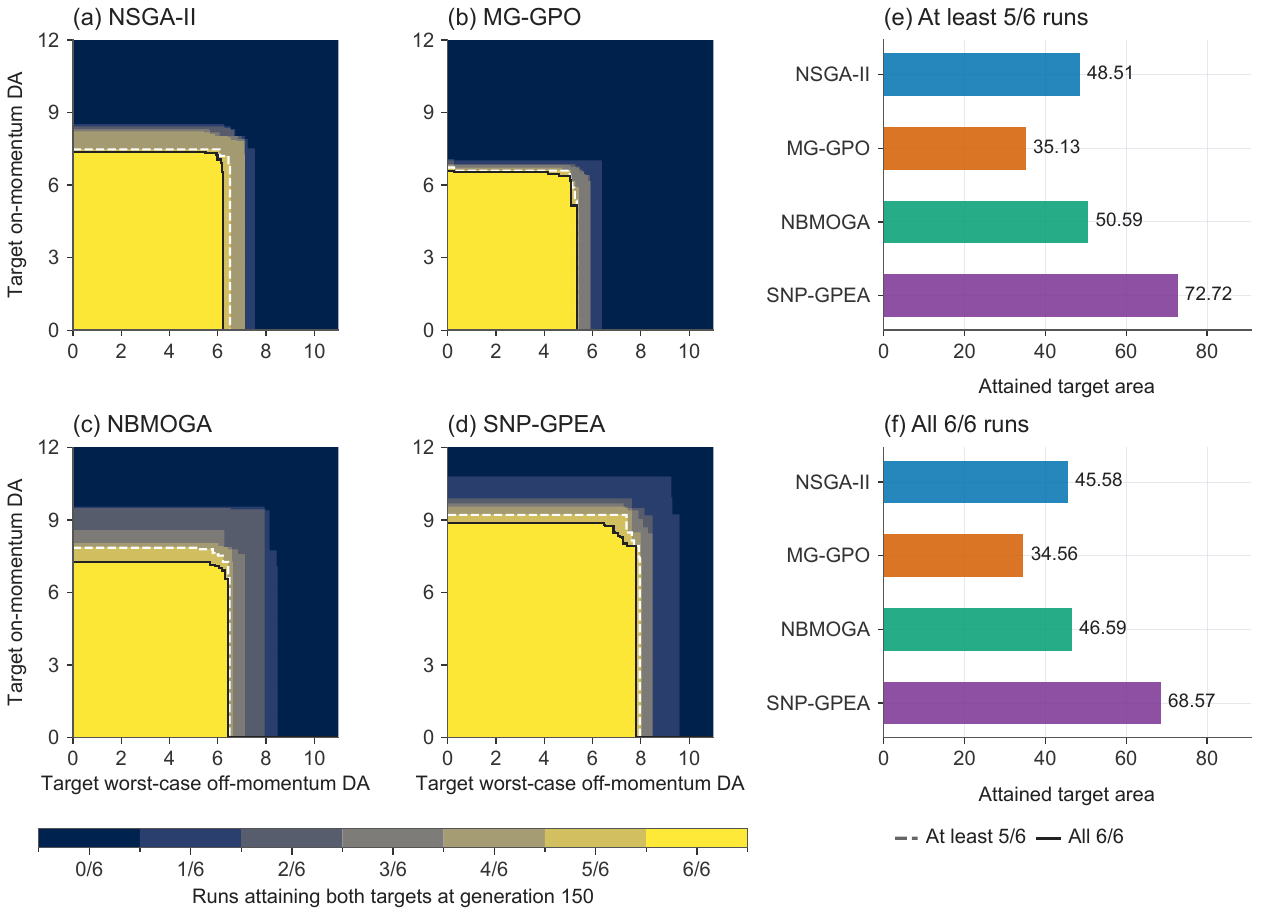}
    \caption{Joint aperture-target attainment at 19,328 FE. (a)--(d) Colors show $K(t_{\rm off},t_{\rm on})$, the number of runs, out of six, in which one evaluated vector attains both target coordinates. White dashed and dark solid boundaries enclose $K\geq5$ and $K=6$, respectively. (e), (f) Areas of these regions within $0\leq t_{\rm off}\leq11$ and $0\leq t_{\rm on}\leq12$.}
    \label{fig:da-attainment}
\end{figure*}

Within the common target rectangle, the area with $K\geq5$ is $72.72$ for SNP-GPEA and $50.59$ for NBMOGA, an increase of 43.7\%. The area with $K=6$ is $68.57$ and $46.59$, respectively, an increase of 47.2\%. Figure~\ref{fig:da-attainment} shows the full count maps. These values are areas in the $(t_{\rm off},t_{\rm on})$ target plane. Their practical meaning is that the SNP-GPEA archives supply a broader range of jointly attainable on- and off-momentum requirements across the six observed initial populations.

While joint-target attainment evaluates whether specified aperture requirements can be met, it does not determine which configuration should be selected from the resulting Pareto archive. Different design priorities may favor a larger on-momentum DA, a larger off-momentum DA, or a balance between them~\cite{Ehrlichman2016,Kranjcevic2021}. To examine these preferences without repeating the optimization, we use a weighted aperture score to rank the previously evaluated configurations. For an evaluated sextupole vector $\vect{u}$, define the weighted aperture score~\cite{Marler2010WeightedSum}
\begin{equation}
    J_w(\vect{u})=wD_{\rm on}(\vect{u})
    +(1-w)D_{\rm off}(\vect{u}),\qquad 0\leq w\leq1.
    \label{eq:ring-weighted-score}
\end{equation}
At $w=0.5$, the score is the arithmetic mean of the two DA indicators. At generation $g$, $J_w^*(g)=\max_{\vect{u}\in\mathcal{H}_g}J_w(\vect{u})$, where $\mathcal{H}_g$ is one run's cumulative evaluated history. This score ranks existing evaluated designs and does not consume additional FE.

\begin{figure*}[!tp]
    \centering
    \widegraphic{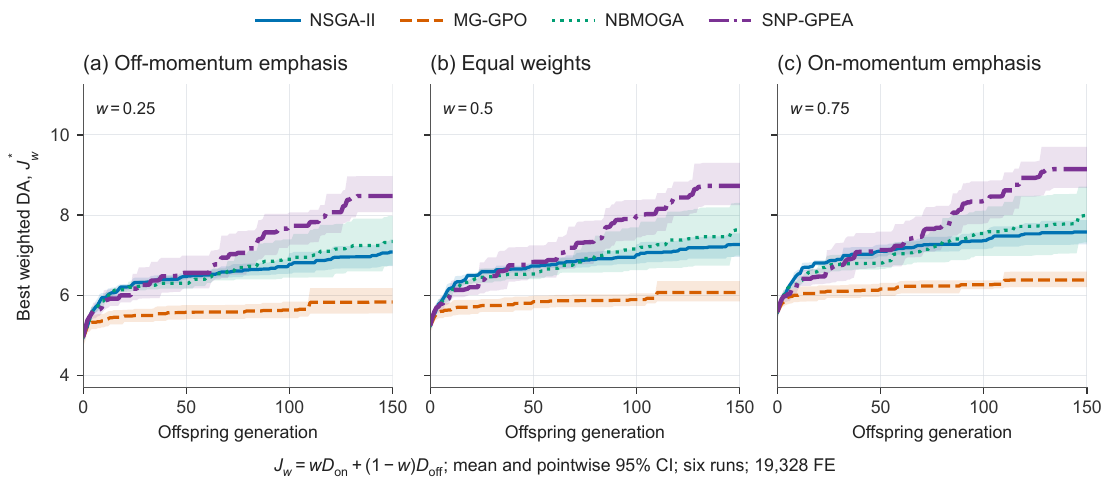}
    \caption{Best evaluated weighted aperture score through generation 150. Panels (a)--(c) correspond to $w=0.25$, $0.5$, and $0.75$, respectively. Lines are arithmetic means over six runs and bands are pointwise 95\% percentile bootstrap intervals from 20,000 whole-run resamples. Generation zero includes the 128 initial evaluations.}
    \label{fig:ring-weighted-convergence}
\end{figure*}

\begin{figure*}[!tp]
    \centering
    \widegraphic{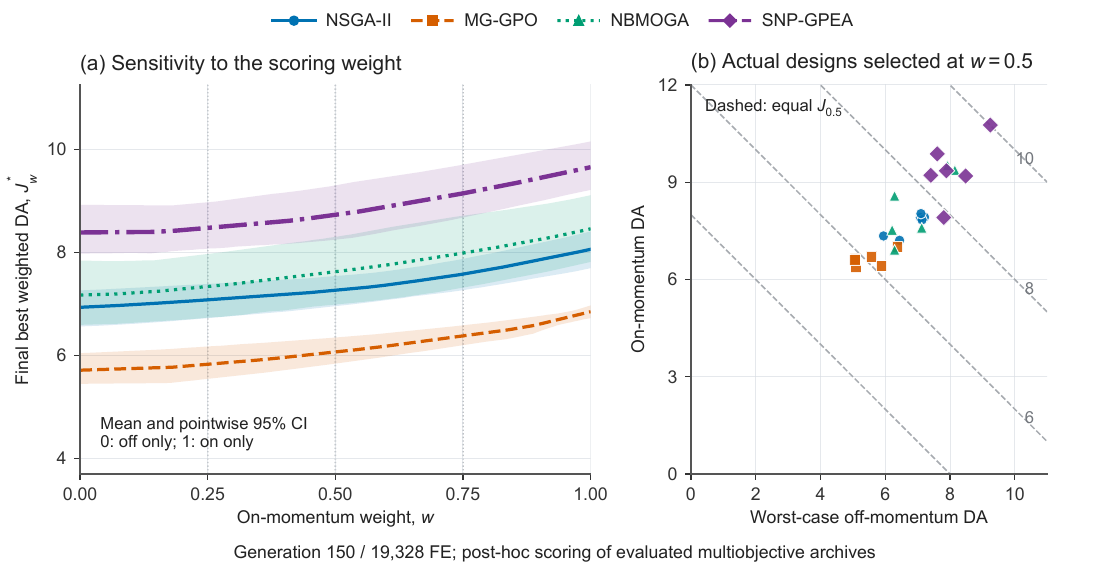}
    \caption{Weight sensitivity and selected aperture pairs at 19,328 FE. (a) Mean best score over six runs with pointwise 95\% bootstrap intervals. The grid includes every breakpoint at which the maximizing archive vector changes. (b) One maximizing evaluated vector per run and algorithm at $w=0.5$. Dashed contours connect aperture pairs with equal weighted scores.}
    \label{fig:ring-weight-sensitivity}
\end{figure*}

At 19,328 FE, SNP-GPEA gives the highest mean best score for the off-momentum-emphasizing, equal, and on-momentum-emphasizing weights $w=0.25$, $0.5$, and $0.75$: $8.475$, $8.728$, and $9.146$, respectively. At equal weights, its mean exceeds NBMOGA's $7.625$ by 14.47\%. Figures~\ref{fig:ring-weighted-convergence} and~\ref{fig:ring-weight-sensitivity} show that this advantage extends across the full interval $0\leq w\leq1$. The same Pareto archive therefore provides solutions for different operational priorities without requiring additional optimization runs.

For the modeled ring, larger $D_{\rm on}$ and $D_{\rm off}$ mean that particles launched farther from the reference orbit remain within the specified tracking bounds over the 4000-turn evaluation. Extending the Pareto front in both coordinates therefore increases the available transverse stability margin across the three evaluated initial momentum conditions, $0$ and $\pm0.5\%$. Broad Pareto-front coverage provides a range of sextupole configurations with different trade-offs between the two aperture objectives. This allows designers to select a preferred balance without specifying a fixed weight before optimization.

\subsubsection{Fixed-FE performance and elapsed time}
\label{sec:ring-cost}

All four algorithms are compared at the same submitted-FE budget of 19,328, including initialization. Table~\ref{tab:da} reports the resulting archive HV and recorded elapsed time at this cutoff. The fixed-FE comparison evaluates the Pareto-front quality achieved by each algorithm, while elapsed time reflects the computational cost of its implementation.

\begin{table}[!htbp]
    \tablestyle
    \caption{Ring HV and elapsed time at 19,328 submitted FE: mean $\pm$ sample standard deviation over six runs.}
    \label{tab:da}
\begin{tabular}{@{}lrr@{}}
\toprule
Algorithm & HV & Elapsed time (h)\\
\midrule
NSGA-II & $55.77 \pm 6.93$ & $18.45 \pm 0.47$\\
MG-GPO & $38.52 \pm 3.86$ & $17.30 \pm 1.58$\\
NBMOGA & $60.93 \pm 13.44$ & $18.00 \pm 0.51$\\
SNP-GPEA & $80.72 \pm 11.82$ & $17.66 \pm 0.28$\\
\bottomrule
\end{tabular}
    \tablenotes{Elapsed time is the cumulative run timer at the same FE cutoff and includes tracking, surrogate computation, candidate processing, and execution overhead.}
\end{table}

The application is an EOP because each submitted lattice setting, specified by twelve sextupole strengths, requires repeated particle tracking across three momentum scans, with surviving trajectories followed for as many as 4000 turns. All runs used 128 allocated CPU workers. For SNP-GPEA, evaluating one offspring generation of 128 lattice settings takes an average of 413.75~s (6.90~min) under parallel execution, calculated over the 150 offspring generations in each of the six runs. Repeated true evaluations therefore remain a substantial computational commitment even with parallel execution.

SNP-GPEA's mean evaluation and elapsed times are 17.36 and 17.66~h, respectively. Their full-precision difference is 18.2~min, or approximately 1.7\% of mean elapsed time. This difference covers all work outside the saved evaluation timers, including NN and GP fitting, acquisition optimization, candidate processing, worker coordination, and other execution overhead. By scoring many directional and genetic candidates without consuming FE, this relatively small amount of additional computation supports more selective use of the submitted-FE budget. At the same submitted-FE budget, SNP-GPEA achieves a higher mean HV than that of every comparator, with all work outside the objective-evaluation timers accounting for only 1.7\% of its mean total elapsed time.

SNP-GPEA's average total elapsed time is also lower than the 18.45~h recorded for NSGA-II. A plausible contributor is that tracking cost depends on the sampled lattice setting. All methods use the same maximum 4000-turn horizon, but lost particles stop being tracked and the number of adaptive boundary probes varies with the observed survival pattern. Consequently, the number of executed particle-turns and the completion time of a parallel batch can vary at equal submitted FE, which leads to different elapsed times. However, the common submitted-FE budget remains the controlled measure of evaluation allocation.
\FloatBarrier
\section{Conclusions}
\label{sec:conclusions}

SSMB dynamic-aperture optimization presents two main challenges: expensive particle-tracking evaluations and the multiobjective trade-off between two objectives. SNP-GPEA addresses these challenges through an integrated surrogate-modeling and search procedure under a limited FE budget. A shared neural prior transfers information across the sampled sextupole-strength space, local GP residual models provide regional corrections and uncertainty, and directional search targets different aperture trade-offs. Genetic variation maintains candidate diversity, while LCB screening selects candidates for true evaluation. Feedback from the evaluated DA values then guides model updates, regional width adjustments, and the redirection of stalled search tasks.

Across almost all selected standard benchmark problems, SNP-GPEA obtains the lowest final mean IGD. Its evaluated archives also represent continuous, curved, and disconnected Pareto fronts. In the ablation study on five benchmark problems, removing the shared NN prior, replacing the regional GP residual models with a single GP residual model per objective, or removing directional local proposals increases the mean final IGD in every case. These results support the contributions of all three components to the overall performance of SNP-GPEA.

For the 600~MeV SSMB ring model, SNP-GPEA achieves a mean archive HV of $80.72$ at the common cutoff of 19,328 submitted FE, compared with $60.93$ for NBMOGA, an increase of 32.5\%. SNP-GPEA achieves a higher HV than each comparator in all six paired runs. Its larger attainment regions indicate that a wider range of joint aperture-target pairs can be reached in at least five or all six observed runs, with both targets met by the same evaluated configuration within each successful run. At the same time, each run still requires many hours of repeated particle tracking. SNP-GPEA's mean elapsed time is 17.66~h, while all recorded work outside objective evaluation accounts for only 1.7\% of that time. The additional surrogate and search computation is therefore small relative to the cost of true evaluations. The numerical results show that SNP-GPEA achieves better convergence and broader coverage of SSMB aperture trade-offs under the same submitted-FE budget and with comparable elapsed time.

Future work will extend SNP-GPEA to other storage-ring lattices and more complex operating constraints, and investigate its scalability to problems with more objectives. Experimental and online validation will also be explored, with particular attention to evaluation noise and machine drift.

\appendix
\section{Numerical settings}
\label{app:implementation}
\setcounter{table}{0}

\subsection{Residual GP and neural prior}

Let $n_{\rm var}$ be the decision-space dimension and let $d=1,\ldots,n_{\rm var}$ index its coordinates. For decision component $u_d$ with lower bound $l_d$ and upper bound $b_d^{\rm U}$, the normalized coordinate is
\begin{equation}
 \bar u_d=\frac{u_d-l_d}{b_d^{\rm U}-l_d}.
 \label{eq:normalized-decision}
\end{equation}
For region $r=1,\ldots,R$ and objective $m=1,\ldots,M$, the squared-exponential covariance with a separate length scale $\ell_{rmd}$ for every decision coordinate is
\begin{equation}
 k_{rm}(\bar{\vect{u}},\bar{\vect{u}}')=
 \exp\!\left[-\frac12\sum_{d=1}^{n_{\rm var}}
 \frac{(\bar u_d-\bar u'_d)^2}{\ell_{rmd}^2}\right].
 \label{eq:kernel}
\end{equation}
The kernel amplitude is one in standardized target units.

Let $U_r$ contain the $n_r$ training decisions in region $r$, $K_{rm}$ be their $n_r\times n_r$ kernel matrix, $I_{n_r}$ the identity matrix, and
$\vect{k}_{rm}(\vect{u})=k_{rm}(U_r,\vect{u})$ the covariance vector between the training inputs and a query. With numerical regularization $\lambda$, define $C_{rm}=K_{rm}+\lambda I_{n_r}$. The vectors $\vect{y}_{rm}$ and $\vect{\eta}_{rm}(U_r)$ contain the standardized targets and NN prior means from Eq.~\eqref{eq:prior}. The standardized posterior mean and variance are
\begin{align}
 \widetilde\mu_{rm}(\vect{u})&=
 \eta_{rm}(\vect{u})+
 \vect{k}_{rm}(\vect{u})^{\mathsf T}C_{rm}^{-1}
 [\vect{y}_{rm}-\vect{\eta}_{rm}(U_r)],\\
 \widetilde\tau_{rm}^2(\vect{u})&=
 \max\!\left\{0,
 k_{rm}(\vect{u},\vect{u})-
 \vect{k}_{rm}(\vect{u})^{\mathsf T}C_{rm}^{-1}
 \vect{k}_{rm}(\vect{u})\right\}.
 \label{eq:gp}
\end{align}
The tilde denotes standardized units. Predictions return to objective units as
$\mu_{rm}=\bar f_{rm}+s_{rm}\widetilde\mu_{rm}$ and
$\tau_{rm}=s_{rm}\widetilde\tau_{rm}$. The predictive variance is conditional on the current NN prior and fitted kernel parameters and supplies the uncertainty term in Eq.~\eqref{eq:lcb}.

Cholesky solves and bounded likelihood optimization are used for fitting. Length scales start at 0.2 and are fitted within $[10^{-3},10^3]$ using interior-point optimization with at most 100 iterations. The regularization is $\lambda=10^{-10}$. A constant local target is represented by its constant value and zero predictive variance.

The shared multi-output NN has two hidden layers with 64 and 32 hyperbolic-tangent units and a linear output layer. MATLAB \texttt{fitnet} uses Levenberg--Marquardt training for at most 3000 selected samples and scaled conjugate gradients for larger training sets. The random training/validation/test fractions are 0.8/0.1/0.1. Training uses at most 1000 epochs, a mean-squared-error goal of $10^{-5}$, a minimum gradient of $10^{-7}$, and a validation stopping count of six. The NN history cap is 60,000 samples, with preference for the 50,000 most recent observations and evenly spaced samples from older data.

At an NN refresh, each output target is standardized by the mean and sample standard deviation of the selected data. A scale smaller than $10^{-10}$ is replaced by one. Compatible network weights initialize the next fit. The fitted preprocessing transforms, target means, and target scales are retained for prediction. NN predictions are first returned to raw objective units and then standardized with the local $\bar f_{rm}$ and $s_{rm}$ in Eq.~\eqref{eq:prior}, allowing one NN to serve regions with different objective ranges.

A queue of ten populations and their offspring supplies a GP pool capped at 1500 samples. Clustering also includes $\max\{2R,\lceil0.2N\rceil\}$ population elites, where $N$ is population size. Squared-distance $k$-medoids with five replicates defines $R=6$ regions, and weighted five-neighbor assignment associates observations and candidates with them. Each regional fit uses 30--200 observations and borrows nearest observations when a region is sparse. Region construction is repeated at model refreshes, with adaptive states transferred by nearest-center matching. The one-region ablations retain the 200-point cap.

\subsection{Prior weighting and model refresh}

Let $c_{rm}$ be the correlation between NN predictions and true target values on the local training pairs, and let $j$ count GP-only refreshes since the preceding NN refresh. The prior weight is
\begin{equation}
 w_{rm}=\begin{cases}
 1,&c_{rm}\geq0.3,\\
 \min\{1,[1-j/2]_+[c_{rm}-0.2]_+\},&c_{rm}<0.3,
 \end{cases}
 \label{eq:weight}
\end{equation}
where $[v]_+=\max\{v,0\}$. This gate gives unit weight to a sufficiently correlated shared trend and attenuates the trend otherwise, leaving the residual GP to represent the remaining local response. An unavailable prior receives zero weight. Joint NN/GP refreshes reset $j$.

\subsection{Search configuration and solver settings}
\label{app:search-settings}

The LCB coefficient is $\kappa=1$, the ASF augmentation is $\rho=10^{-3}$, and each objective scale has a floor of $10^{-8}$. The number of directional local tasks is $n_{\rm loc}=\operatorname{round}(0.5N)$, giving 64 tasks in the ring study and 250 in the analytical studies. Initially, $\lfloor0.75n_{\rm loc}\rfloor$ parents are selected by rank and crowding distance and the remainder are sampled from the other population members. Half the tasks use parent-derived directions, $\lceil0.1n_{\rm loc}\rceil$ target individual-objective extremes, and the rest target less occupied reference directions. The reference set contains 50 positive vectors plus coordinate extremes, with a $10^{-3}$ component floor and a reference margin equal to 0.05 times the objective scale. A direction with repeated stagnation is withheld for three generations before reuse.

The candidate portfolio contains $10N$ genetic decisions in equal crossover and mutation shares, in addition to the directional proposals. Cross-region crossover uses the parameters in Table~\ref{tab:operator-settings}. Gaussian mutation uses scales 0.01, 0.05, and 0.2 times the decision-variable ranges. Each coordinate is selected with probability $1/n_{\rm var}$ and every mutation changes at least one coordinate. Candidates are clipped to the bounds. Sparse-direction screening receives 25\% of the evaluated batch. Duplicate removal and completion maintain exactly $N$ submitted decisions.

For parent $i$ and decision coordinate $d$, let $\Delta_{rd}$ be the observed range in its assigned region $r$, and let $v_{id}$ be the 90th--10th percentile span among its 40 nearest observations. The base regional width $b_{rd}$, data-adjusted width $\omega_{id}$, and final full search width $H_{id}$ are
\begin{align}
 b_{rd}&=0.2\Delta_{rd}+10^{-4},\\
 \omega_{id}&=\max\{10^{-4},
 \min(2b_{rd},\max(0.5b_{rd},v_{id}+10^{-4}))\},\\
 H_{id}&=\min\{b_d^{\rm U}-l_d,
 \max(10^{-4},L_r\omega_{id})\},
 \label{eq:local-width}
\end{align}
where $L_r$ is the evaluation-feedback multiplier for region $r$. The search interval is
$[u_{id}-H_{id}/2,u_{id}+H_{id}/2]\cap[l_d,b_d^{\rm U}]$.
Distances use normalized decision coordinates. The additive $10^{-4}$ width floor is in the raw unit of the corresponding coordinate.

The epigraph form of Eq.~\eqref{eq:asf} rescales active box coordinates to $[0,1]$ and uses sequential quadratic programming, with an interior-point retry when needed. Each solve permits 10,000 iterations and 500,000 surrogate function calls. The constraint tolerance is $10^{-7}$, finite-difference step $10^{-5}$, and step tolerance $10^{-10}$. A pool of 16 surrogate-scored repair candidates supplies an admissible proposal when required. These operations do not consume submitted FE.

The evaluated-improvement tolerance is $\max(10^{-12},\allowbreak 10^{-3}|A_{\rm parent}|)$. In Eq.~\eqref{eq:error}, $\epsilon_{\rm err}=10^{-3}$, and a discrepancy above 3 requests model-error adaptation for a non-improving proposal. A progress fraction above 0.6 for three successive attempted batches multiplies $L_r$ by 1.2, up to 4. Otherwise, an error fraction of at least 0.3 for two batches multiplies it by 0.8. A multiplier below 0.1 resets to 1. Subject to the refresh intervals, model refresh is requested when at least 0.3 of the finite discrepancies exceed 3 or a prediction is unavailable.

\subsection{Comparator and indicator settings}
\label{app:comparison-settings}

NSGA-II uses binary rank/crowding tournaments, simulated binary crossover, and polynomial mutation. For MG-GPO, $m_1=m_2=20$ are the mutation- and crossover-pool multipliers, and the LCB coefficient at offspring generation $g\geq1$ is $2(0.85)^g$. Its training set contains the preceding evaluated offspring and surviving population. The normalized-input kernel, regularization, length-scale bounds, and 100-iteration likelihood fit use the same numerical settings as the SNP-GPEA residual GPs, with a constant mean.

NBMOGA uses one hidden layer of 32 units, scaled conjugate-gradient training, at most 1000 epochs, and training/validation fractions 0.85/0.15. The network is first trained at $t=t_a=4$ and is subsequently retrained every four iterations using newly evaluated data accumulated since the preceding fit. Surrogate generations create $5N$ candidates, retain $\lceil1.1N\rceil$ by predicted rank and crowding, and sample $N$ for true evaluation. The implemented generation index starts at zero, with direct genetic evaluation while $t\leq t_a$ and first training at $t=t_a$.

\begin{table}[!htbp]
\tablestyle
\caption{Genetic-operator parameters. Here $p_c$ is crossover probability, $\eta_c$ and $\eta_m$ are the crossover and polynomial-mutation distribution indices, and $p_m$ is the expected mutation count in the polynomial operator.}
\label{tab:operator-settings}
\begin{tabular}{@{}lrrrr@{}}
\toprule
Study & $p_c$ & $\eta_c$ & $p_m$ & $\eta_m$\\
\midrule
Ring model & 0.9 & 12 & 1 & 18\\
Analytical benchmarks and ablations & 1 & 20 & 1 & 20\\
\bottomrule
\end{tabular}
\tablenotes{These values apply to the corresponding operators in all four algorithms. SNP-GPEA portfolio crossover uses $p_m=0$. Its separate mutation candidates use the Gaussian scales above.}
\end{table}

Random initialization is controlled separately for each run. For a given run index, algorithms use the same seed and initial decisions. Analytical IGD is computed using 2000 reference points sampled from each problem's theoretical Pareto front. For each evaluated archive, up to 500 unique nondominated points are selected using a deterministic maximin procedure with ideal--nadir normalization. IGD is then calculated in the original objective units according to Eq.~\eqref{eq:igd}.
\section*{Data and code availability}
The SNP-GPEA MATLAB implementation is publicly available under the MIT License at \url{https://github.com/hul22/SNP-GPEA} (version 0.1.0-rc2; validated with MATLAB R2024b)~\cite{Hu2026SNPGPEA}. The package contains the SNP-GPEA source code and brief documentation. PlatEMO v4.16 is required and must be obtained separately from the official PlatEMO GitHub repository.

\section*{CRediT authorship contribution statement}
\noindent\textbf{Lei Hu}\enspace Conceptualization, Formal analysis, Investigation, Methodology, Software, Visualization, Writing -- original draft.

\noindent\textbf{Zhilong Pan}\enspace Supervision, Writing -- review \& editing.

\noindent\textbf{Jingyuan Zhao}\enspace Resources, Writing -- review \& editing.

\noindent\textbf{Chuanxiang Tang}\enspace Supervision, Writing -- review \& editing.

\noindent\textbf{Xiujie Deng}\enspace Writing -- review \& editing.

\section*{Funding}
This research did not receive any specific grant from funding agencies in the public, commercial, or not-for-profit sectors.

\section*{Declaration of competing interests}
The authors declare that they have no known competing financial interests or personal relationships that could have appeared to influence the work reported in this paper.

\bibliographystyle{elsarticle-num}
\bibliography{references}
\end{document}